\documentclass[sigconf,round]{acmart}

\AtBeginDocument{%
  }

\usepackage{multirow}
\usepackage{booktabs}
\usepackage{siunitx}
\usepackage{placeins}
\usepackage{float}
\usepackage{enumitem}
\usepackage{pifont}
\usepackage{tikz}
\newtheorem{definition}{Definition}
\newsavebox{\halfball}
\savebox{\halfball}{\tikz[baseline=-0.5ex]{%
  \draw (0,0) circle (1.7pt);%
  \fill (0,-1.7pt) arc (-90:90:1.7pt) -- cycle;}}

\usepackage{xcolor}
\graphicspath{{figures/}}
\definecolor{severeRed}{HTML}{d62728}
\definecolor{mildAmber}{HTML}{e07b00}
\definecolor{calmGreen}{HTML}{1b7837}
\definecolor{bcBlue}{HTML}{2166ac}
\definecolor{nobcRed}{HTML}{d6604d}

\copyrightyear{2026}
\acmYear{2026}
\setcopyright{cc}
\setcctype{by}
\acmConference[SIGSPATIAL '26]{The 34th ACM International Conference on Advances in Geographic Information Systems}{November 03--06, 2026}{Riverside, CA, USA}
\acmBooktitle{The 34th ACM International Conference on Advances in Geographic Information Systems (SIGSPATIAL '26), November 03--06, 2026, Riverside, CA, USA}
\acmDOI{10.1145/3841645.3843344}
\acmISBN{979-8-4007-2950-8/2026/11}

\usepackage{cuted}
\usepackage{capt-of}
\begin{document}
\raggedbottom 

\title{CoastCast: An AI Surrogate for Coastal Storm Surge and Water Level Prediction}

\author{Saiful Islam}
\email{saiful.islam@ufl.edu}
\affiliation{%
\department{Department of Computer \& Information Science \& Engineering}
  \institution{University of Florida}
  \country{Gainesville, FL, USA}
}

\author{Zelin Xu}
\email{zelin.xu@ufl.edu}
\affiliation{%
\department{Department of Computer \& Information Science \& Engineering}
\institution{University of Florida}
  \country{Gainesville, FL, USA}
}

\author{Maitane Olabarrieta}
\email{maitane.olabarrieta@essie.ufl.edu}
\affiliation{%
\department{Department of Civil \& Coastal Engineering}
\institution{University of Florida}
  \country{Gainesville, FL, USA}
}

\author{Zhe Jiang}
\email{zhe.jiang@ufl.edu}
\affiliation{%
\department{Department of Computer \& Information Science \& Engineering}
\institution{University of Florida}
  \city{Gainesville}
  \state{FL}
  \country{USA}
}

\author{Atieh Alipour}
\email{atieh.alipour@noaa.gov}
\affiliation{%
  \institution{Coast Survey Development Laboratory, NOAA}
  \city{Silver Spring}
  \state{MD}
  \country{USA}
}

\author{Saeed Moghimi}
\email{saeed.moghimi@noaa.gov}
\affiliation{%
  \institution{Coast Survey Development Laboratory, NOAA}
  \city{Silver Spring}
  \state{MD}
  \country{USA}
}

\author{Soroosh Mani}
\email{soroosh.mani@noaa.gov}
\affiliation{%
  \institution{Coast Survey Development Laboratory, NOAA}
  \city{Silver Spring}
  \state{MD}
  \country{USA}
}

\begin{abstract}
Storm surge and resulting rise in water level are primary contributors to coastal flooding during hurricanes and other extreme weather events, making accurate multi-day forecasting of both critical for flood warning and emergency management. While coastal numerical models provide physically rigorous predictions, their high computational cost limits real-time forecasting and large-scale scenario analysis. Recent deep learning surrogates offer improved time efficiency but remain constrained by limited training data (storm events are rare) and short forecast horizons. To address these limitations, we present \textit{CoastCast}, a deep learning surrogate trained on eight NVIDIA B200 GPUs over 40 years of NOAA Coastal Ocean Reanalysis (CORA) data in the northeastern U.S. and Atlantic Ocean. Given the initial ocean state and future atmospheric and astronomical forcings together with coastal boundary conditions, CoastCast forecasts hourly water levels over multi-day horizons. Built upon a spatiotemporal window-attention architecture, the model captures both local coastal variability and long-range dependencies across space and time.
 Extensive experimental evaluations in a 2-year test period show that CoastCast achieves overall RMSEs of 0.008\,m for storm surge and 0.019\,m for water level in hindcast mode. It produces a full 132-hour forecast in 4.5 seconds on a single NVIDIA B200 GPU. We also conduct case studies on eight events, evaluating performance at key NOAA gauge locations in coastal areas vulnerable to storm surge.
\end{abstract}




\maketitle

\section{Introduction}



Storm surge, the abnormal coastal water level rise driven by strong onshore winds and low atmospheric pressure, is the primary driver of coastal flooding during hurricanes and one of the most destructive natural hazards threatening human life and infrastructure \cite{noaa_nhc_surge}. Surge is one component of the \emph{water levels} observed within storms, which consists of \emph{storm surge}, astronomical tides, seasonal and climatic water level variations and, in nearshore and estuarine environments, wave setup, wave runup, and freshwater riverine discharge~\citep{vousdoukas2016coastal}. With nearly 40\% of the global population living within 100\,km of coastlines~\cite{radfar2024nature} and U.S.\ flood-related losses estimated at \$179.8--\$496.0\ billion annually~\cite{jec2024floodcosts}, fast and accurate multi-day forecasting of storm surge and relevant water level is critical for coastal flood warning and emergency management. It also helps the insurance and reinsurance industry speed up catastrophe models for risk pricing and capital allocation. 
Traditionally, storm surge forecasting is conducted by running numerical models of the Reynolds Averaged Navier-Stokes equations \cite{neumann2017strong} on a high-performance computing (HPC) platform, which is both expensive and time-consuming, making it infeasible for real-time high-resolution forecasting and large-scale scenario analysis (e.g., model ensemble for uncertainty quantification). The last few years have witnessed a rapid transformation of the field driven by the advances of deep learning and the emerging GPU computational architecture. The main idea is to train neural network surrogates of numerical models \cite{qin2023mlstormsurgereview}, and once pre-trained, the networks can generate simulations with a much faster speed and with a smaller energy footprint.

However, several challenges make the training of deep learning surrogates non-trivial \citep{tiggeloven2021deep, qin2023mlstormsurgereview}. First, the training signal for extreme surge is scarce (a handful each year) and highly imbalanced. The vast majority of the data is dominated by astronomical tides with near-zero surge, biasing models toward the calm regime and away from the rare, high-impact events that matter most \citep{qin2023mlstormsurgereview}.
Second, the model needs to learn temporal dynamics that operate on very different timescales. Tides are quasi-periodic, superimposing diurnal and semidiurnal oscillations, whereas surge is a transient, slowly accumulating process that builds from onset to peak and decays over a multi-day event.
Third, these dynamics are governed by distinct external forcings and their interactions. Tides are driven by the gravitational forcing of the moon and sun, surge by atmospheric forcing (winds and sea-level pressure). The two interact nonlinearly, requiring the model to capture multi-scale, long-range physical dependencies in both space and time.
Finally, learning these spatiotemporal patterns over multiple variables and temporal snapshots is computationally demanding   \citep{zhou2024surrogate, radfar2024nature}.

Table~\ref{tab:related} summarizes related works on coastal and ocean forecasting. Physically based forecast systems such as ADCIRC-based STOFS-2D-Global~\cite{dietrich2012performance,stofs2022} and SCHISM-based STOFS-3D~\cite{ye2023stofs3d} are rigorous but cost hours on HPC clusters, precluding real-time and large-ensemble use. Data-driven methods are faster yet differ in what they predict. Some methods correct the residual errors (bias) of physical models~\cite{GIAREMIS2024104532, alipour2026neurocast}. Others emulate surge or water level directly~\cite{frifra2024harnessing, yang2024tropical, jahangiri2025bilstm, zhou2024surrogate, convLSTM2025surge, jiang2021digital, zhu2025pinnsurge,xu2025accelerate}, but are trained on tens to hundreds of synthetic storms or simulation records spanning only years to about a decade, and remain limited to short horizons, single-step prediction, or point and coarse-grid representations. 
The recent decade-long ROMS-based surrogate \cite{xu2025coastalbench} emulates coastal water level, temperature and salinity, but the dataset has a small spatial footprint that does not cover sufficient surge events. Large-scale AI weather models~\cite{bi2023accurate, lam2023graphcast, nguyen2024scaling} attain strong global skill, yet predict the atmospheric forcings that drive surge---not coastal water levels---at a coarse $\sim$25\,km resolution. In summary, none of these existing works forecasts surge and water level at km-scale resolution over multi-day horizons while trained on decades of reanalysis data.

\begin{strip}
\vspace{-2pt}
\centering
\scriptsize
\setlength{\tabcolsep}{3pt}
\captionof{table}{Comparison of representative coastal/ocean forecasting approaches.
Forecast-horizon bands follow WMO ranges~\cite{wmo485} (short ${\le}72$\,h, medium $72$--$240$\,h, extended $240$--$720$\,h); --- denotes not reported; EWL = extreme water level.}
\label{tab:related}
\begin{tabular}{@{}l l >{\raggedright\arraybackslash}p{2.0cm} l >{\raggedright\arraybackslash}p{1.75cm} >{\raggedright\arraybackslash}p{2.4cm} c l@{}}
\toprule
\textbf{Representative Work(s)} & \textbf{Architecture} & \textbf{Prediction Target}
  & \textbf{Type} & \textbf{Forecast Horizon} & \textbf{Training Data}
  & \textbf{Dependency} & \textbf{Computation} \\
\midrule
STOFS-2D~\cite{stofs2022}, STOFS-3D~\cite{ye2023stofs3d}
  & Hydrodynamic solver & Surge \& water level & Physical model & Short--medium (${\le}120$\,h)
  & N/A & spatiotemporal & Hours (HPC) \\  \hline
Giaremis et al.~\cite{GIAREMIS2024104532}
  & LSTM & Water level & ML post-proc. & Short (${\le}18$\,h)
  & 61 historical storms & Temporal & --- \\
NeuroCast~\cite{alipour2026neurocast}
  & FNO+GNO & Water level & ML post-proc. & Medium (${\le}180$\,h)
  & STOFS guidance + gauges & spatiotemporal & --- \\
Gharehtoragh \& Johnson~\cite{zhou2024surrogate}
  & MLP & Peak surge & Data-driven & Static (peak field)
  & 25/100-yr return-period EWL scenarios & Spatial & --- \\
Zhao et al.~\cite{convLSTM2025surge}
  & ConvLSTM & Surge & Data-driven & Short ($48$\,h)
  & 446 synthetic storms & spatiotemporal & --- \\
Jiang et al.~\cite{jiang2021digital}
  & FNO & Sea-surface height & Data-driven & Nowcast ($\sim$1\,h)
  & 1-yr ocean sim & Spatial & minutes (CPU) \\
Xu et al.~\cite{xu2025accelerate}
  & Transformer & Tidal wave & Data-driven & Extended ($\sim288$\,h)
  & 1-yr ROMS sim & spatiotemporal & Seconds (GPU) \\
Xu et al.~\cite{xu2025coastalbench}
  & Transformer & Water level, temp, salinity
  & Data-driven & Short (${\le}72$\,h)
  & 8-yr ROMS sim & spatiotemporal & Seconds (GPU) \\
Zhu et al.~\cite{zhu2025pinnsurge}
  & PINN & Surge & Physics-informed & Short ($48$\,h)
  & 5-yr surge sim & Temporal & --- \\
Pangu~\cite{bi2023accurate}, GraphCast~\cite{lam2023graphcast}, Stormer~\cite{nguyen2024scaling}
  & Transformer / GNN & Global weather forcings & Data-driven & Medium (${\le}240$\,h)
  & $\sim$40-yr reanalysis & spatiotemporal & Seconds (GPU/TPU) \\
\midrule
\textbf{\textit{CoastCast} (ours)}
  & \textbf{Transformer} & \textbf{Surge \& water level} & \textbf{Data-driven}
  & \textbf{Medium ($132$\,h)} & \textbf{40-yr reanalysis} & \textbf{spatiotemporal}
  & \textbf{Seconds (GPU)} \\
\bottomrule
\end{tabular}
\vspace{-2pt}
\end{strip}
To fill these gaps, we propose \textit{CoastCast}, a deep-learning surrogate for storm surge anomaly and water level forecasting at hourly, 2-km resolution over multi-day horizons for the northeastern U.S.\ coast. CoastCast is trained on 40 years (1979--2018) of NOAA CORA reanalysis~\cite{Callahan2024}. From the CORA water levels, we isolate the astronomical tide through harmonic analysis \cite{codiga2011unified} and recover the non-tidal surge anomaly as the Lanczos low-pass--filtered residual \cite{LanczosFilteringinOneandTwoDimensions}.

\begin{figure}[H]
  \centering
  \includegraphics[width=0.5\textwidth]{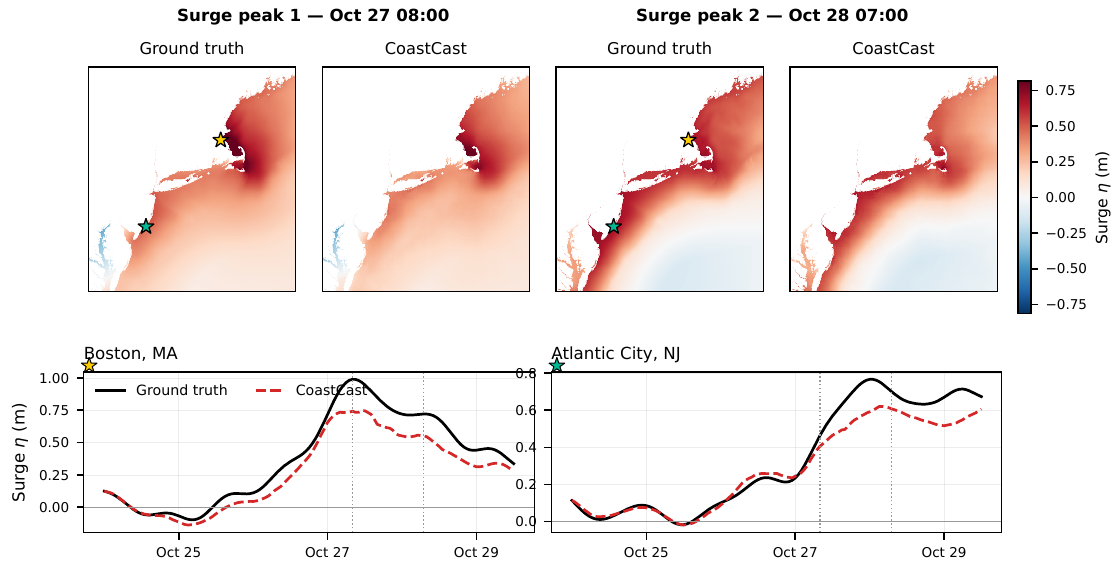}
\caption{\textbf{A single 132-h \textit{CoastCast} forecast of the Halloween nor'easter.}
Top: CORA (ground truth) vs.\ \textit{CoastCast} surge predictions at two storm peaks ($+80$ and $+103$\,h) in a selected sub-region.
Bottom: surge time series at Boston, MA and Atlantic City, NJ (ground truth solid, \textit{CoastCast} dashed).}
  \label{fig:results}
\end{figure}

This decomposition serves two purposes: it yields clean targets for a dedicated surge surrogate, and---more importantly---it lets us do stratified sampling by surge magnitude to balance the rare high-surge windows and common calm windows during training. \textit{CoastCast} comprises two separately trained surrogates, one for surge and one for water level, each taking the initial water level together with future forcings (atmospheric for surge, and astronomical added for water level), static bathymetry, and open-boundary conditions. The models make multi-day predictions by stacking a 12-hour model in an auto-regressive rollout. On a two-year held-out test period (2021--2022) the models attain overall RMSEs of $0.008$\,m (surge) and $0.019$\,m (water level) and produce a full 132-hour forecast in $4.5$ seconds on a single NVIDIA B200 GPU.
We will also release the trained model weights to the coastal research community. 
Figure~\ref{fig:results} illustrates one such forecast of an extreme nor'easter, reproducing the surge structure at both storm peaks and tracking its multi-day evolution.

\textbf{Scope.} This study targets the northeastern U.S.\ coast, a tide-dominated regime, and models water levels on a resampled 2-km grid rather than CORA's native high-resolution mesh. Our evaluation centers on extratropical and winter-storm events, including nor'easters and bomb cyclones. Extension to tropical cyclones, native-grid resolution, and broader domains is left to future work.

\section{Problem Formulation}
\label{sec:problem}

\subsection{Preliminaries}

\begin{definition}[Water level decomposition]
Water level $\zeta$ is decomposed into a tidal component $\tau$, a low-frequency
non-tidal component $\eta$, and a residual $\varepsilon$:
\begin{equation}
\zeta=\tau+\eta+\varepsilon,
\end{equation}
where $\tau$ denotes the astronomical tide, $\eta$ denotes the filtered
non-tidal (surge) anomaly, and $\varepsilon$ contains the remaining
high-frequency variability not retained in either component.
\end{definition}
Here, we use harmonic analysis as a \emph{detiding} procedure to decompose the
astronomical tidal component $\tau$. Harmonic analysis represents the tide in
terms of its astronomical constituents, whose combined contribution yields the
periodic tidal signal. Subtracting $\tau$ from the total water level $\zeta$
therefore produces a \emph{non-tidal residual}, which contains the meteorological
response together with any remaining high-frequency variability. We then apply a
$14$\,h Lanczos low-pass filter to isolate its low-frequency (subtidal)
component, defining the surge anomaly $\eta$ used as the prediction target.
The remaining high-frequency component is denoted by $\varepsilon$.

\textit{CoastCast} is instantiated for two targets: the \emph{surge} anomaly model
predicts $\eta$, the \emph{water level} (WL) model predicts $\zeta$.

\begin{definition}[Initial Condition (IC)]
The IC is the initial field at time $t{=}0$, which anchors 
the forecast. Concretely, $\mathbf{x}_0 = \eta_0$ for the surge model and 
$\mathbf{x}_0 = \zeta_0$ for the WL model.
\end{definition}

\begin{definition}[Boundary condition (BC)]
As our study domain $\Omega$ is a spatially cropped region of the ocean, surge energy enters through its open ocean boundary. The boundary condition $\mathbf{x}_t\big|_{\partial\Omega}$ is defined as the values on the outer rim at every future  lead $t \ge 1$, where $\partial\Omega$ is the rim of width $b_w$ pixels.
\end{definition}
Note that the BC here is based on high-quality reanalysis data (hindcast mode). In the forecast mode, the BC can be coarse water levels from global model forecasts. 

\begin{definition}[Forcing]
External drivers at every lead time:
\begin{itemize}[leftmargin=1.2em,nosep]
  \item \emph{Atmospheric}:
        $\mathbf{F}^{\mathrm{atm}}_t=(u_{10},v_{10},p_{\mathrm{msl}})_t$ ---
        10\,m zonal/meridional wind and mean sea-level pressure. These fields are provided to both the surge and water-level models.
  \item \emph{Astronomical}:
        $\mathbf{F}^{\mathrm{ast}}_t=(\mathbf{A}^{\mathrm{lunar}},\mathbf{A}^{\mathrm{solar}})_t$ are spatial raster fields representing lunar and solar altitude angles over the modeling domain, and $\mathbf{g}_t\in\mathbb{R}^{7}$ is a global astronomical feature vector containing the Earth--Moon distance, Earth--Sun distance, Moon--Earth--Sun angle, lunar declination, solar declination, and normalized lunar and solar tidal-forcing proxies. These astronomical features are provided to the \emph{WL} model to represent tide-generating effects.
\end{itemize}
\end{definition}

\begin{definition}[Bathymetry]
A time-invariant channel $\mathbf{b}(s)$ encodes the log-transformed ocean depth $d(s)$ at each grid cell $s$:
\begin{equation}
    \mathbf{b}(s) = \log(1+d(s)),
\end{equation}
letting the model have prior knowledge of coastal geometry, as shallower regions tend to amplify surge more than deeper offshore areas.
\end{definition}

\subsection{Problem Definition}
We formulate the coastal water-level forecasting task as learning a deep neural network mapping that captures complex coastal hydrodynamics, conditioned on the initial ocean state, future boundary conditions, external atmospheric and astronomical forcings, and bathymetry. We model two complementary targets with two separately trained surrogates: (i) the surge anomaly, primarily driven by atmospheric forcing, and (ii) the water level, which additionally integrates astronomical tidal forcing to capture astronomical tide and tide--surge interaction.

We forecast over a coastal region $\Omega\subset\mathbb{R}^2$ discretised on a regular $H\times W$ grid. Each cell $s$ is either ocean or land. $\mathcal{M}\subseteq\Omega$ denotes the set of valid ocean cells, and all losses and metrics are evaluated only on $\mathcal{M}$ (land is masked). Formally, we define our problem as follows:

\noindent{\bf Input:}\\
$\bullet$ An initial coastal state field $\mathbf{x}_0 \in \mathbb{R}^{H\times W}$ representing either storm-surge anomaly or water level at forecast initialization.\\
$\bullet$ A sequence of atmospheric forcing fields $\{\mathbf{F}^{\mathrm{atm}}_t\}_{t=1}^{T-1}\in\mathbb{R}^{H\times W}$, where $\mathbf{F}^{\mathrm{atm}}_t=(u_{10},v_{10},p_{\mathrm{msl}})_t$.\\
$\bullet$ A sequence of astronomical forcings $\{\mathbf{F}^{\mathrm{ast}}_t\}_{t=1}^{T-1}\in\mathbb{R}^{H\times W}$ and global astronomical feature vectors $\{\mathbf{g}_t\}_{t=1}^{T-1}\in\mathbb{R}^{7}$, only for water-level forecasting.\\
$\bullet$ A sequence of boundary conditions $\{\mathbf{x}_t|_{\partial\Omega}\}_{t=1}^{T-1}$.\\
$\bullet$ A static bathymetry field $\mathbf{b}\in\mathbb{R}^{H\times W}$.\\
{\bf Output:}\\
$\bullet$ A sequence of future coastal-state fields $\widehat{\mathbf{Y}}  = {\hat{\mathbf{y}}_1,\ldots,\hat{\mathbf{y}}_{T-1}}= f_\theta(\mathbf{x}_0,\{\mathbf{F}^{\mathrm{atm}}_t\}_{t=1}^{T-1},
\{\mathbf{F}^{\mathrm{ast}}_t\}_{t=1}^{T-1},
\{\mathbf{g}_t\}_{t=1}^{T-1},
\{\mathbf{x}_t|_{\partial\Omega}\}_{t=1}^{T-1},
\mathbf{b}), \hat{\mathbf{y}}_t\in\mathbb{R}^{H\times W}$,
where $f_{\theta}$ is the surrogate parameterized by $\theta$. For the surge model, $\mathbf{y}_t=\eta_t$ denotes the storm-surge anomaly field, and for the WL model, $\mathbf{y}_t=\zeta_t$ denotes the water level field.\\

{\bf Objective:}\\
$\bullet$ Minimize the lead-weighted forecasting error
\begin{equation}\label{eq:loss}
  \mathcal{L}(\theta)=
  \mathbb{E}_{\pi}\!\left[
  \sum_{t=1}^{T-1} w_t\,
  \frac{1}{|\mathcal{M}|}\sum_{s\in\mathcal{M}}
  \big(\hat{y}_t(s)-y_t(s)\big)^2 \right],
\end{equation}
where $w_t$ are per-lead weights ($w_0{=}0$ since the IC is not predicted), $\pi$ is a surge-stratified sampling distribution designed to alleviate the severe imbalance between calm and extreme surge conditions.



\begin{figure}[t]
  \centering
  \includegraphics[width=0.82\linewidth,height=0.82\linewidth]{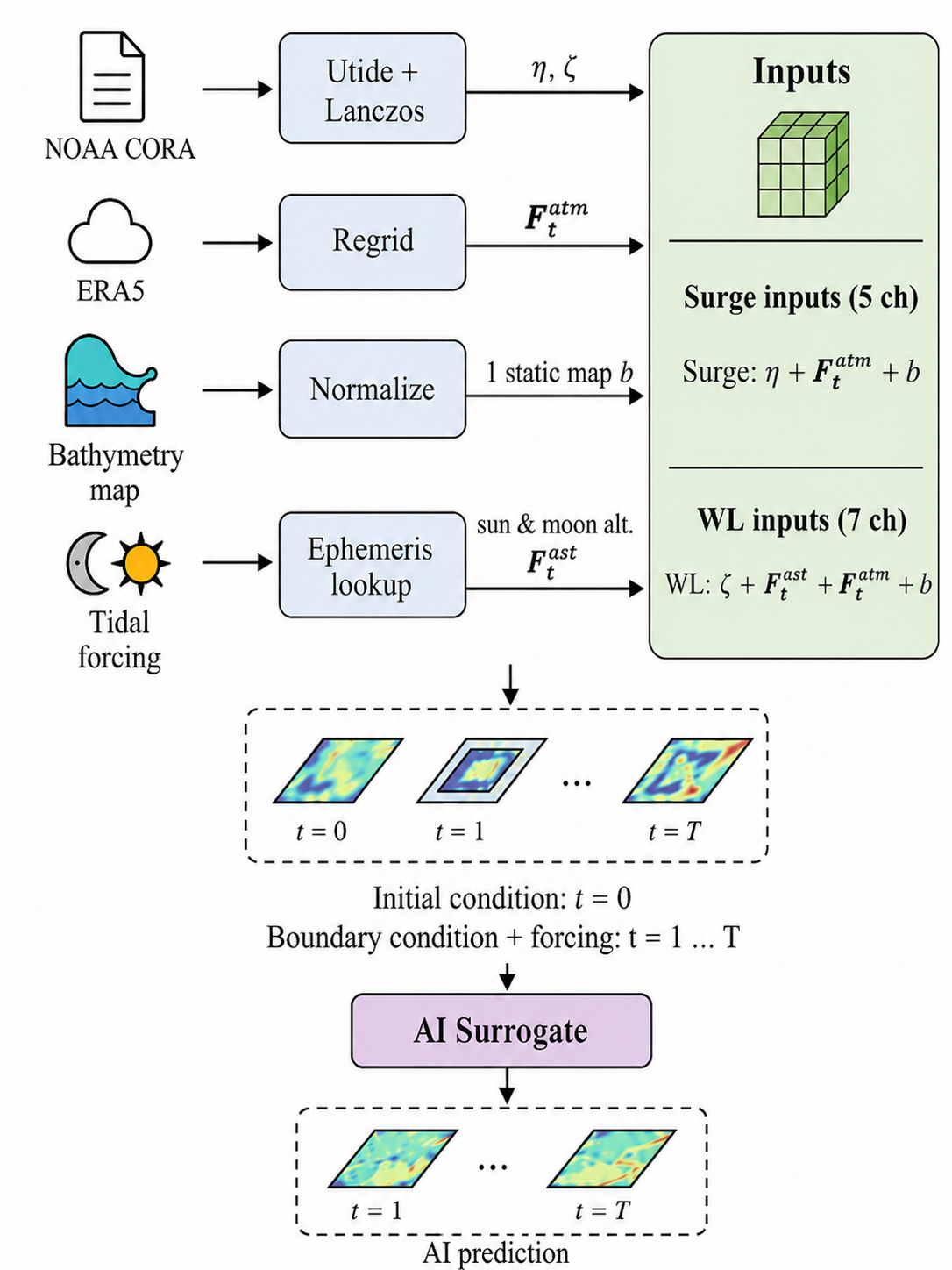}
  \caption{\textbf{Input construction.} For each lead slot $t$ the ocean-state
    channel $c_t$ (initial condition at $t{=}0$; open-boundary rim \& forcings only at
    $t\ge1$), and
    static bathymetry $\mathbf{b}$ are stacked into the spatiotemporal tensor
    $\mathbf{X}$, which the surrogate $f_\theta$ maps to the forecast sequence
    $\widehat{\mathbf{Y}}$.}
  \label{fig:inputconstruction}
\end{figure}

\section{Dataset}
\label{sec:dataset}

\textit{CoastCast} is built on a large-scale, high-resolution, AI-ready coastal
water-level dataset that we assemble for the U.S.\ East Coast from three sources:
(i)~NOAA Coastal Ocean Reanalysis (CORA) water levels~\cite{Callahan2024},
(ii)~10\,m winds and mean sea-level pressure from ERA5 atmospheric reanalysis \cite{era5}, and (iii)~hourly astronomical tidal forcings.
Below, we describe the study area and spatial coverage, the construction and
tidal/surge decomposition of the dataset, and its surge climatology, which
together motivate the modeling choices in Section~\ref{sec:method}.

\subsection{Spatial Coverage}
\begin{figure}[h]
  \centering
  \includegraphics[width=\linewidth]{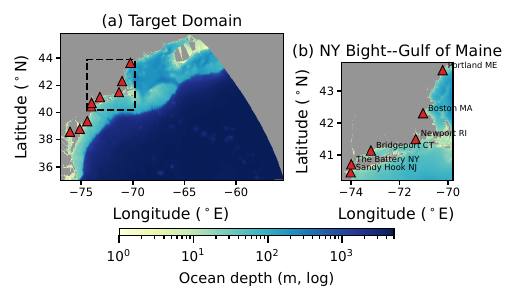}
  \caption{\textbf{Study area and bathymetry.}
    \textbf{(a)} Full $603\times934$ ($\sim$2\,km) grid over the U.S.\ East Coast;
    ocean depth on a log scale, land grey, dashed box marks the panel-(b) zoom.
    \textbf{(b)} New York Bight to Gulf of Maine. Red triangles: the nine NOAA
    CO-OPS evaluation gauges.}
  \label{fig:studyarea}
\end{figure}

The study region spans the U.S.\ East Coast from Cape Hatteras to the Gulf of
Maine ($35$--$46^\circ$N, $77$--$55^\circ$W), discretised on a regular
$603\times934$ grid at $\sim$$2$\,km resolution ($\sim$$0.018^\circ$ latitude
$\times$ $0.023^\circ$ longitude). Of the $563{,}202$ grid cells, $350{,}171$
($62.2\%$) are ocean; land cells are masked and excluded from all training and
evaluation. Figure~\ref{fig:studyarea} shows the domain and the model
bathymetry, which spans $0.8$--$5576$\,m and ranges from the broad, shallow
Mid-Atlantic Bight shelf to the deep open Atlantic. A static bathymetry channel
($\log(1+d)$, z-scored) supplies the network with the coastal geometry that
governs surge amplification in shallow water and bays. Nine NOAA CO-OPS tide
gauges (triangles) spanning the domain are used for case studies 
in Section~\ref{sec:results}.

\subsection{Dataset Construction}
\begin{figure}[t]
  \centering
  \includegraphics[width=\linewidth]{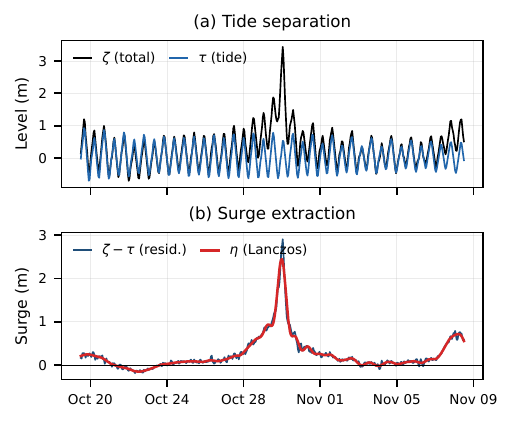}
  \caption{\textbf{Water-level decomposition} at The Battery, NY (Hurricane
    Sandy, Oct--Nov 2012). \textbf{(a)} water level $\zeta$ (black) split
    into the astronomical tide $\tau$ (blue) and a non-tidal residual.
    \textbf{(b)} A $14$\,h Lanczos filter isolates the surge anomaly $\eta$ (red)
    from the residual $\zeta-\tau$ (blue).}
  \label{fig:decomp}
\end{figure}

\paragraph{Water level decomposition.}
CORA provides $44$ years (1979--2022) of hourly water level $\zeta$ at
every ocean cell, yielding $385{,}704$ hourly fields. To obtain clean training
targets we decompose $\zeta=\tau+\eta+\varepsilon$ into the astronomical tide $\tau$,
the surge anomaly $\eta$, and a high-frequency remainder $\varepsilon$. We first estimate
$\tau$ per cell by harmonic analysis; the raw non-tidal residual $\zeta-\tau$ still
contains high-frequency noise, so we apply a $14$\,h Lanczos low-pass filter to
isolate the surge anomaly $\eta$. Figure~\ref{fig:decomp} illustrates the procedure for
Hurricane Sandy (Oct--Nov 2012) at The Battery, NY: panel~(a) shows the harmonic tide
tracking the tidal oscillation of $\zeta$, and panel~(b) shows the Lanczos filter
recovering a smooth surge signal (peaking at $2.44$\,m) from the noisy residual.
The surge model is trained on $\eta$; the water level model is trained on
$\zeta$ directly.

\paragraph{Forcings and static inputs.}
ERA5 atmospheric fields---10\,m zonal and meridional wind ($u_{10},v_{10}$) and
mean sea-level pressure ($p_{\mathrm{msl}}$)---are regridded to the CORA grid and
supplied to both models. The water level model additionally ingests
astronomical forcing: per-timestep lunar and solar spatial altitude maps plus a
vector of seven global gravitational scalars computed with the \texttt{skyfield} Python package, enabling it to represent the
tide--surge interaction that shapes $\zeta$. 

\begin{table}[t]
\centering
\caption{CoastCast dataset specifications.}
\label{tab:dataset}
\setlength{\tabcolsep}{6pt}
\begin{tabular}{ll}
\toprule
\textbf{Property} & \textbf{Value} \\
\midrule
Data source   & NOAA CORA reanalysis~\cite{Callahan2024} \\
Time Period               & 1979--2022 (44\,yr) \\
Temporal resolution  & hourly ($385{,}704$ steps) \\
Spatial Domain               & $35$--$46^\circ$N, $77$--$55^\circ$W \\
Resampled spatial grid         & $603\times934$ ($563{,}202$ cells) \\
Spatial resolution           & $\sim$$0.018^\circ\!\times\!0.023^\circ$ ($\sim$2\,km) \\
\# of ocean cells          & $350{,}171$ cells \\
Depth range          & $0.8$--$5576$\,m \\
Prediction targets              & surge anomaly $\eta$; water level $\zeta$ \\
Atmospheric forcings  & ERA5 $u_{10},v_{10},p_{\mathrm{msl}}$ \\
Astronomical forcings & lunar/solar maps $+$ 7 global scalars \\
Static spatial feature         & Ocean bathymetry \\ 
\bottomrule
\end{tabular}
\end{table}

\subsection{Surge Climatology and Class Imbalance}
\begin{figure}[t]
  \centering
  \includegraphics[width=\linewidth]{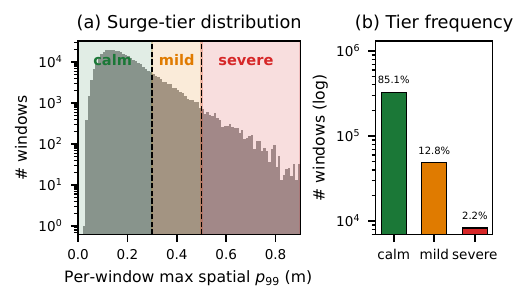}
\caption{\textbf{Surge climatology and class imbalance.}
\textbf{(a)} Distribution of per-window maximum spatial $p_{99}$ surge anomaly over 44 years (log scale), with tier thresholds at $0.3$ and $0.5$\,m. \textbf{(b)} Tier frequencies; severe events comprise only $2.2\%$ of samples.}
  \label{fig:tiers}
\end{figure}

While astronomical tides are deterministic and spring tide events with high water levels occur every $\sim$15 days, high water levels due to the surge are stochastic and less frequent. Therefore, coastal water-level data are severely imbalanced: extreme surge is rare relative
to the tide-dominated background. To quantify this, we label every
$T$-slot training window by the maximum, over its forecast slots, of the spatial
$99$th percentile ($p_{99}$) of the surge anomaly, and classify it by surge
magnitude into three tiers used during training: \emph{calm} ($p_{99}<0.3$\,m),
\emph{mild} ($0.3$--$0.5$\,m), and \emph{severe} ($\geq0.5$\,m); the $0.3$\,m
lower bound is on the order of the lowest ($\sim$$1$\,ft) inundation level
flagged by the U.S.\ National Weather Service storm-surge guidance~\cite{noaa_nhc_surge}. Across the $385{,}693$
windows, $85.0\%$ are calm, $12.8\%$ are mild, and only $2.2\%$ ($8{,}316$
windows) are severe (Figure~\ref{fig:tiers}). Left uncorrected, this imbalance
biases learning toward the calm background; we therefore adopt a surge-tier
weighted sampler (calm\,:\,mild\,:\,severe $=1\!:\!3\!:\!30$) so that rare high-surge windows are over-represented
during training.

\section{CoastCast}
\label{sec:method}

\begin{figure}[t]
  \centering
  \includegraphics[width=\linewidth,height=\linewidth]{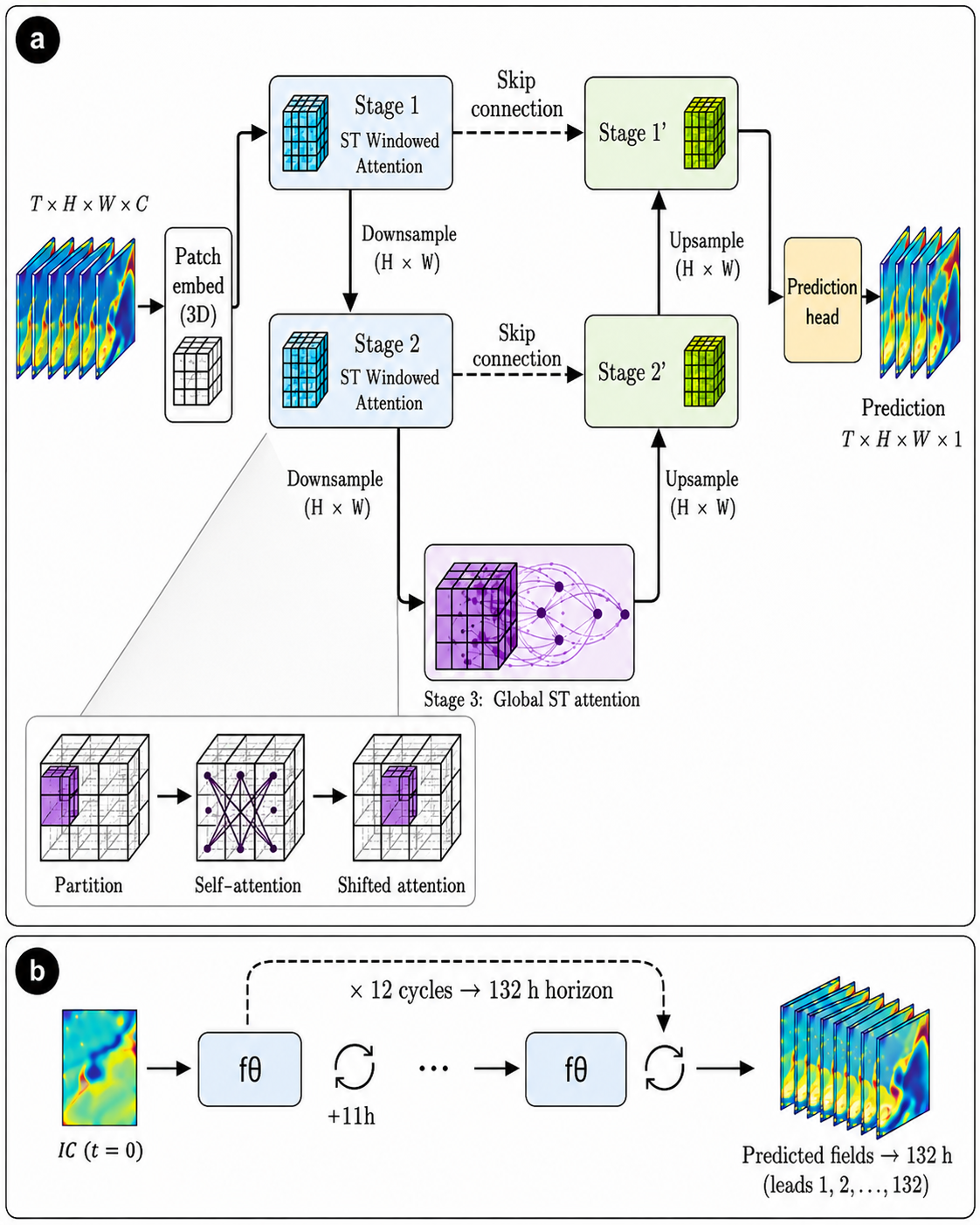}
  \caption{\textbf{Overview of the \textit{CoastCast} forecasting pipeline:}
\textbf{(a)}~the surrogate with windowed and global attention,
and
\textbf{(b)}~autoregressive inference to a $132$\,h horizon.}
  \label{fig:workflow}
\end{figure}

Figure~\ref{fig:workflow} summarizes the \textit{CoastCast} pipeline. Multivariate
inputs including ocean state, atmospheric forcing, astronomical forcing, and
static bathymetry are stacked into a single spatiotemporal volume in which the
ocean-state channel carries the initial condition at $t{=}0$ and the open-boundary rim at
future leads. This input is then processed by a surrogate $f_\theta$ and rolled out
autoregressively at inference to a 132\,h horizon (\S\ref{sec:inference}).
Our design addresses three challenges of spatiotemporal data \cite{ijgi4042306},
\textbf{(C1)} \emph{spatial autocorrelation} - nearby water levels are
strongly dependent, violating the i.i.d.\ assumption, \textbf{(C2)} the \emph{multi-scale
effect} - dynamics span estuary to basin scales, so a single
analysis scale is insufficient, and \textbf{(C3)} \emph{long-range spatial and temporal
dependency} - the dynamic of surge and water levels are driven by forcings that interact with each other well beyond adjacent pixels and consecutive hours.

\subsection{Model Architecture}
\label{sec:surrogate}
Each lead $t$ contributes the channel stack
$\mathbf{X}_t=[\,c_t,\ \mathbf{F}^{\mathrm{atm}}_t,\ \mathbf{F}^{\mathrm{ast}}_t,\ \mathbf{b}\,]$,
where the ocean-state channel $c_t$ carries the initial condition at $t{=}0$ and only the
boundary rim at $t\ge1$. Both models share the atmospheric forcings; the WL model additionally ingests the astronomical channels $\mathbf{F}^{\mathrm{ast}}_t$ and the global vector $\mathbf{g}_t$.

As shown in Figure~\ref{fig:workflow}, the surrogate model $f_\theta$ is designed to address the spatiotemporal forecasting challenges outlined above, i) windowed spatiotemporal attention models local spatial autocorrelation
(C1), ii) the hierarchical patch-merging encoder with a multi-scale decoder with skip connection addresses the
multi-scale effect (C2), and iii) a full-attention bottleneck captures spatial tele-coupling (C1)
and dependencies across all forecast leads (C3).

\paragraph{Joint state--forcing patch embedding.}
Instead of tokenizing the ocean state in isolation, we embed the ocean state, the
atmospheric and astronomical forcings, the boundary rim, and the static bathymetry
jointly. Let $p_h$ and $p_w$ denote the spatial patch height and width, $C$ the
number of input channels, and $d$ the token embedding dimension. Within each non-overlapping $p_h\!\times\!p_w\!\times\!1$ patch, the
co-located values of all $C$ channels are concatenated and linearly projected to a
$d$-dimensional token. Each token thus encodes the local water-level state together with the
wind, pressure, and bathymetric forcing that collectively drive surge variability, representing
the local dependence structure directly rather than treating co-located variables as
independent inputs (C1). The embedding projects a token representation
$\mathbf{Z}^{(0)}\in\mathbb{R}^{d\times h\times w\times T}$ (a channel-first, time-last permutation of the $T{\times}C{\times}H{\times}W$ input), where
$h=H/p_h$ and $w=W/p_w$, while preserving the temporal dimension. Spatial and temporal positional embeddings are added to encode
the spatiotemporal structure of the sequence. For the WL
model, the domain-scale astronomical state is further incorporated as a
lead-dependent additive bias:
\begin{equation}
  \mathbf{Z}^{(0)} = \mathrm{Embed}(\mathbf{X}) + \mathbf{E}^{\mathrm{spatial}} + \mathbf{E}^{\mathrm{time}} .
\end{equation}
Here, $\mathbf{E}^{\mathrm{spatial}}$ and $\mathbf{E}^{\mathrm{time}}$ denote the
spatial and temporal positional embeddings.

\paragraph{Spatiotemporal window attention.}
Inspired by Swin Transformer family~\cite{liu2021swin, liu2022video, liu2022swin}, spatial autocorrelation (C1) is treated not as a nuisance but as the signal to model in our encoder layer where 
at each stage tokens are partitioned into local spatiotemporal windows spanning both space and time, and
multi-head self-attention learns data-dependent dependence among neighboring coastal locations
and consecutive forecast leads:

\begin{equation}
\begin{aligned}
\mathrm{Attn}(\mathbf{Z}_w)
&=\mathrm{softmax}\!\left(
\frac{\mathbf{Q}\mathbf{K}^{\top}}{\sqrt{d_h}}
\right)\mathbf{V},\\
\mathbf{Q},\mathbf{K},\mathbf{V}
&=\mathbf{Z}_w\mathbf{W}^{Q},
\mathbf{Z}_w\mathbf{W}^{K},
\mathbf{Z}_w\mathbf{W}^{V}.
\end{aligned}
\end{equation}
where $\mathbf{Z}_w\in\mathbb{R}^{N_w\times d}$ is the token matrix within a local
spatiotemporal attention window, $N_w$ is the number of tokens in that window,
$\mathbf{Q}$, $\mathbf{K}$, and $\mathbf{V}$ are the query, key, and value
projections of $\mathbf{Z}_w$ through learnable matrices
$\mathbf{W}^{Q}$, $\mathbf{W}^{K}$, and $\mathbf{W}^{V}$; $h_e$ denotes the
number of attention heads and $d_h=d/h_e$ is the per-head dimension. Positional
structure is supplied by the absolute spatiotemporal embeddings
($\mathbf{E}^{\mathrm{pos}}$, $\mathbf{E}^{\mathrm{time}}$) added before
attention, while the shifted windows employ an additive mask that confines
each token's attention to its contiguous window. Since each window spans space
and time jointly, the model couples local coastal patterns with their
short-term evolution. To resolve the
multi-scale effect (C2), instead of committing to a single analysis scale, we applied cyclic shifting that
exchanges information across neighboring windows, and patch merging builds a hierarchy of
progressively coarser resolutions, from $5{\times}5$-pixel patches up to basin scale. Deeper
layers therefore integrate larger coastal regions capturing
long-range surge propagation whereas the skip connections let the decoder fuse all
scales when reconstructing the output fields to preserve the fine details.

\paragraph{Bottleneck global attention.}
Spatiotemporal window attention alone is insufficient to handle tele-coupling, including remote forcing propagated through open-boundary conditions that influences interior water levels (C1), as well as interactions among temporally distant forecast horizons (C3). After two stages of spatial downsampling, the bottleneck representation
$\mathbf{Z}_b \in \mathbb{R}^{d \times h_b \times w_b \times T}$ becomes compact enough to apply
full spatiotemporal self-attention over the entire latent grid, where $h_b$ and $w_b$ denote the spatial height and width of the bottleneck token grid. Formally, if $(M_h,M_w,M_t)$ denotes the local attention-window size along height, width, and time in the windowed-attention blocks, the attention window expands at the bottleneck to the global window. Thus, every bottleneck token attends to every other token in the latent spatiotemporal domain, enabling direct, single-hop information exchange between any two coastal locations and any two forecast leads. Tele-coupled spatial dependencies and cross-lead temporal dependence are thus modeled without propagating through intermediate windows. This global representation is then decoded with skip connections to produce $\widehat{\mathbf{Y}}$.

\subsection{Training and Inference}
\label{sec:inference}

The two models differ only in target and output parameterization. For surge forecasting, the target anomaly typically represents a small departure from the prevailing ocean state. Hence, the model learns a
\emph{residual} about the initial state, $\hat{y}_t=\mathbf{x}_0+f_\theta(\mathbf{X})_t$, reducing target variance and simplifying the learning task. The water level model predicts $\zeta$ \emph{directly}
($\hat{y}_t=f_\theta(\mathbf{X},\mathbf{g})_t$), since $\zeta$ is dominated by the large
astronomical tide and swings far from $\mathbf{x}_0$, making an absolute target better posed.

Both models are trained with the land-masked, lead-weighted mean-squared error of
Eq.~\eqref{eq:loss}, evaluated only on ocean cells $\mathcal{M}$, with per-lead weights $w_t$
($w_0{=}0$, as the IC is given) and land cells NaN-masked out of the gradient. To counter the
severe class imbalance (\S\ref{sec:dataset}), windows are drawn by the surge-tier
\emph{stratified} sampler $\pi$: each pass fills fixed per-tier quotas that set the
calm:mild:severe ratio to $1\!:\!3\!:\!30$, so rare severe windows are seen far more often than
their population frequency; reported aggregate losses are reweighted back to population
proportions for unbiased evaluation.

A single forward pass yields $T{-}1$ hourly leads. To reach the $132$\,h horizon we autoregressively roll the
model out. The final predicted field becomes the next initial condition,
the boundary rim and ERA5/astronomical forcings are advanced to the following window, and
$f_\theta$ is re-applied. The carried-over state extends the model's effective temporal memory
beyond a single window to the full horizon, propagating long-range temporal dependencies (C3)
across rollout steps. Each step costs one forward pass over the $603\times934$ grid,
yielding full multi-day forecasts at a fraction of the cost of a numerical solver.





\section{Evaluation}
\label{sec:results}

\subsection{Experimental Setup}
\textbf{Data and split.} We use a chronological split of the 44-year record: train
1979--2018, validate 2019--2020, and evaluate on the held-out \textbf{2021--2022} test
period. Surge metrics are computed over all ocean pixels and the eleven intra-window
forecast leads ($+1\ldots+11$\,h); skill beyond $11$\,h is obtained by autoregressive
rollout to the $132$\,h horizon and reported over the eight case-study events;
long-horizon skill curves are shown out to $120$\,h ($5$ days).
\textbf{Compute and optimization.} Both models share the same $6.0$\,M-parameter backbone architecture
and are trained on $8\times$ NVIDIA B200 GPUs (HiPerGator) with AdamW
($\text{lr}=3\!\times\!10^{-4}$, weight decay $10^{-5}$), a ReduceLROnPlateau schedule, and an
effective batch sizes of $128$ (surge) and $96$ (WL) for $15$k steps; inference runs on a single GPU. The backbone uses a three-stage hierarchical encoder with embedding
width $64$. Each stage applies a small number of spatiotemporal attention blocks
with increasing channel capacity and attention heads, while local attention windows
and patch merging progressively enlarge the receptive field. Full architectural and training hyperparameters are provided in
Appendices~\ref{app:architecture}--\ref{app:hyperparams}.
\textbf{Metrics.} We report ocean-pixel RMSE, MAE, and $R^2$ (equivalently NSE),
per-gauge errors at nine NOAA CO-OPS stations.
\textbf{Baselines.} We compare against two representative data-driven architecture families
trained under the \emph{identical} protocol (same data, same sample split,
and $15$k-step training schedule, so the comparison isolates architecture as the primary variable): 
\textbf{ConvLSTM-UNet} and spatiotemporal \textbf{3D-CNN} (Conv3D U-Net).

\subsection{Overall Accuracy}
\begin{figure}[t]
  \centering
  \includegraphics[width=\linewidth,height=\linewidth]{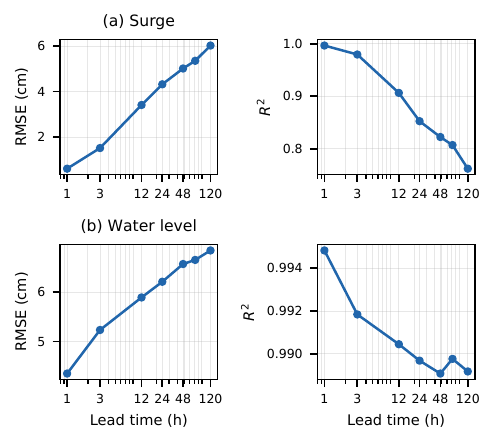}
  \caption{\textbf{Forecast skill vs.\ lead time}, aggregated over the eight case-study
    events (log-scaled lead axis). \textbf{(a)} Surge model and \textbf{(b)} water level
    model; RMSE (left) and $R^2$ (right). The surge $R^2$ stays above $0.85$ through $24$\,h,
    while the WL model holds $R^2\!\geq\!0.99$ out to $120$\,h.}
  \label{fig:skill}
\end{figure}

On the full 2021--2022 test set the surge model attains an overall RMSE of \textbf{0.008\,m}
(MAE $0.004$\,m, $R^2=0.99$), and accuracy holds up even on the rare severe events
($R^2\approx0.99$ across calm, mild, and severe windows;
Table~\ref{tab:results_main}), indicating that the model retains skill beyond the tide-dominated majority of the
training distribution. Under the same protocol the water level
model reaches an overall RMSE of \textbf{0.019\,m} (MAE $0.011$\,m, $R^2=1.00$), rising only
from $0.014$\,m at $+1$\,h to $0.021$\,m at $+11$\,h. Against the baselines, CoastCast cuts overall
RMSE roughly threefold ($0.008$\,m vs.\ $0.022$\,m for ConvLSTM-UNet and $0.023$\,m for the
3D-CNN) at a comparable parameter budget. Its tier-wise evaluation further shows
that $R^2$ remains above $0.98$ across calm, mild, and severe windows (Table~\ref{tab:results_main}). Figure~\ref{fig:skill} reports skill as a
function of forecast lead, aggregated over the eight case-study events. The surge model
degrades gracefully under rollout, with $R^2$ remaining above $0.85$ through $24$\,h; the
water level model is markedly more stable, sustaining $R^2\!\geq\!0.99$ all the way to
$120$\,h with RMSE growing only from $0.059$ to $0.068$\,m, since the dominant tidal signal is
highly predictable. Per-gauge surge RMSE ranges $0.017$--$0.028$\,m across the nine stations
(per-station breakdown in Appendix~\ref{app:extra}).
Table~\ref{tab:results_main}c shows \textit{CoastCast}'s advantage increases with forecast horizon. During autoregressive rollout, the baselines degrade sharply, surge $R^2$ collapses to $0.10$ (ConvLSTM-UNet)
and $0.30$ (3D-CNN) at $120$\,h, whereas \textit{CoastCast} retains $R^2=0.76$ (surge) and $0.99$ (WL),
roughly $2\times$ lower RMSE than either baseline at $12$\,h, widening to as much as $3$--$5\times$ by $120$\,h.

\begin{table}[t]
\centering
\caption{Quantitative evaluation (2021--2022 test set). \textbf{(a)},\,\textbf{(b)} over all ocean
pixels; \textbf{(c)} autoregressive rollout skill at the nine gauges, mean over the eight case-study
events.}
\label{tab:results_main}

{\small\textbf{(a) Single-pass accuracy, averaged over leads $+1h$ to $+11$\,h}}\\[1pt]
{\footnotesize\setlength{\tabcolsep}{4pt}
\begin{tabular}{llcccc}
\toprule
\textbf{Task} & \textbf{Model} & \textbf{RMSE} & \textbf{MAE} & \textbf{$R^2$} & \textbf{Par.} \\
\midrule
\multirow{3}{*}{Surge}
 & 3D-CNN        & 0.023\,m & 0.013\,m & 0.90 & 5.4\,M \\
 & ConvLSTM-UNet & 0.022\,m & 0.012\,m & 0.92 & 5.4\,M \\
 & \textbf{CoastCast} & \textbf{0.008\,m} & \textbf{0.004\,m} & \textbf{0.99} & 6.0\,M \\
\midrule
\multirow{3}{*}{WL}
 & 3D-CNN        & 0.069\,m & 0.049\,m & 0.98 & 5.4\,M \\
 & ConvLSTM-UNet & 0.076\,m & 0.055\,m & 0.98 & 5.4\,M \\
 & \textbf{CoastCast} & \textbf{0.019\,m} & \textbf{0.011\,m} & \textbf{0.99} & 6.0\,M \\
\bottomrule
\end{tabular}}

\vspace{4pt}
{\small\textbf{(b) CoastCast breakdowns of (a)} (RMSE\,m\,/\,$R^2$)}\\[1pt]
{\scriptsize\setlength{\tabcolsep}{3pt}
\begin{tabular}{l ccc ccc}
\toprule
 & \multicolumn{3}{c}{\textbf{by surge tier}} & \multicolumn{3}{c}{\textbf{by lead}} \\
\cmidrule(lr){2-4}\cmidrule(lr){5-7}
\textbf{Task} & calm & mild & severe & $+1$h & $+6$h & $+11$h \\
\midrule
Surge & .007/.99 & .010/.99 & .013/.99 & .002/1.00 & .008/.99 & .011/.98 \\
WL   & .018/.99 & .023/.99 & .025/.99 & .014/.99 & .020/.99 & .021/.99 \\
\bottomrule
\end{tabular}}

\vspace{4pt}
{\small\textbf{(c) Long-horizon rollout} (gauge RMSE\,m\,/\,$R^2$)}\\[1pt]
{\scriptsize\setlength{\tabcolsep}{3pt}
\begin{tabular}{ll ccccc}
\toprule
\textbf{Task} & \textbf{Model} & \textbf{12h} & \textbf{24h} & \textbf{48h} & \textbf{72h} & \textbf{120h} \\
\midrule
\multirow{3}{*}{Surge}
 & 3D-CNN   & 0.069/.61 & 0.087/.47 & 0.100/.40 & 0.108/.38 & 0.144/.30 \\
 & ConvLSTM & 0.061/.69 & 0.086/.49 & 0.117/.27 & 0.173/.14 & 0.244/.10 \\
 & \textbf{CoastCast} & \textbf{0.034/.91} & \textbf{0.043/.85} & \textbf{0.050/.82} & \textbf{0.054/.81} & \textbf{0.060/.76} \\
\midrule
\multirow{3}{*}{WL}
 & 3D-CNN   & 0.159/.96 & 0.175/.94 & 0.217/.92 & 0.258/.87 & 0.314/.85 \\
 & ConvLSTM & 0.173/.93 & 0.226/.90 & 0.248/.90 & 0.227/.92 & 0.227/.90 \\
 & \textbf{CoastCast} & \textbf{0.059/.99} & \textbf{0.062/.99} & \textbf{0.066/.99} & \textbf{0.067/.99} & \textbf{0.068/.99} \\
\bottomrule
\end{tabular}}
\end{table}

\subsection{Ablation Study}
\label{sec:ablation}
\begin{figure}[t]
  \centering
  \includegraphics[width=\linewidth]{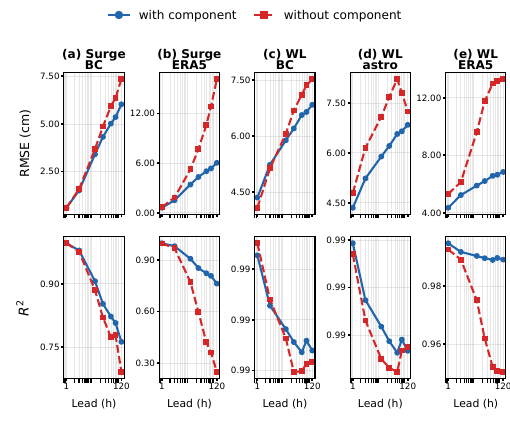}
  \vspace{-0.5em}
  \caption{\textbf{Ablation study} (event-aggregated, per forecast lead; top row:
  RMSE, bottom row: $R^2$; solid = with component, dashed = without). Surge model
  with vs.\ without \textbf{(a)} boundary-condition (BC) injection and \textbf{(b)}
  atmospheric forcing; WL model with vs.\ without \textbf{(c)} BC,
  \textbf{(d)} astronomical forcing, and \textbf{(e)} atmospheric forcing. }
  \label{fig:ablation}
\end{figure}

We ablate three physically motivated components: (i) open-boundary condition
(BC) rim injection, (ii) atmospheric (wind/pressure) forcing, and
(iii) astronomical forcing (WL model only), retraining each variant identically
with one component removed (Figure~\ref{fig:ablation}). Atmospheric forcing stands out to be the most impactful as removing it nearly triples the rollout
RMSE at $120$\,h ($6.0\!\to\!16.2$\,cm) and collapses $R^2$ from $0.76$ to $0.25$
(Fig.~\ref{fig:ablation}b) for surge model; for the WL model it roughly doubles the RMSE
($6.8\!\to\!13.3$\,cm, $R^2$ $0.99\!\to\!0.95$; Fig.~\ref{fig:ablation}e),
confirming that wind and pressure drive the non-tidal signal in both tasks. BC
injection also helps the surge model as single-window RMSE rises from $0.008$ to
$0.009$\,m without it (Fig.~\ref{fig:ablation}a), and the gap widens under long
rollout. For the tide-dominated WL model, the BC benefit is smaller but
still positive at long leads (Fig.~\ref{fig:ablation}c). Astronomical forcing
yields a consistent improvement for the WL model (Fig.~\ref{fig:ablation}d),
lowering rollout RMSE by $\sim$15--20\% at 12--48\,h, as it supplies the tidal
phase information that the surge-only channels lack.

\subsection{Computational Time Cost}
\begin{figure}[t]
  \centering
  \includegraphics[width=0.92\linewidth]{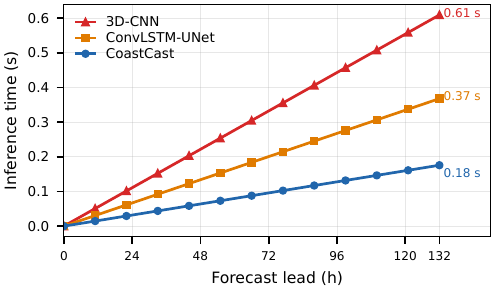}
  \caption{\textbf{Inference time vs.\ forecast lead.} Compute-only network forward-pass time
    (excluding the shared data I/O and forcing assembly that dominate end-to-end wall time) under
    autoregressive rollout to $132$\,h.}
  \label{fig:computetime}
\end{figure}

On a single NVIDIA B200 GPU, \textit{CoastCast} produces a complete $132$-hour (5.5-day) forecast over
the $603\times934$ domain in $4.5$\,s end-to-end---wall-clock time dominated by data I/O and
forcing assembly; the surge and water level models run at the same cost. Over this same full
$132$\,h rollout the network forward passes alone total only $0.18$\,s. On this compute-only
basis, which excludes the shared I/O (Figure~\ref{fig:computetime}), \textit{CoastCast} reaches
the $132$\,h horizon $2$--$3.4\times$ faster than the ConvLSTM-UNet ($0.37$\,s) and 3D-CNN
($0.61$\,s) baselines---all timed over the full $132$\,h rollout---with the gap widening at
longer leads. Compared with reported
operational numerical ocean-model runtimes, which often require hours on large CPU
allocations for multi-day basin-scale forecasts, these timings suggest that
\textit{CoastCast} could support rapid scenario evaluation and ensemble-style forecasting on a
single accelerator. Training is comparably inexpensive: each surrogate converges in about $15$ hours on eight NVIDIA B200 GPUs (DDP, $15{,}000$ steps), so the full two-model system is trained end-to-end in under a day---and, as above, inference then needs only a single such GPU.

\subsection{Data and Model Scaling Effect}
\label{sec:scaling}
\begin{figure}[H]
  \centering
  \includegraphics[width=\columnwidth]{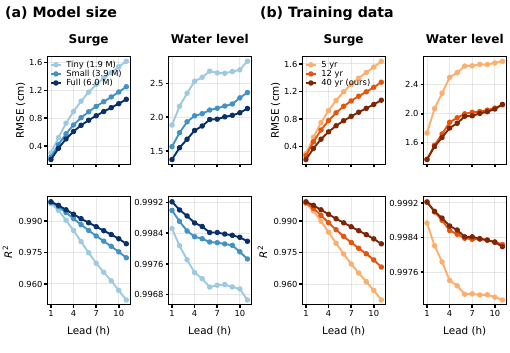}
  \caption{\textbf{Scaling behavior.} Per-lead RMSE and $R^2$ on the held-out
  test set for surge and water level.
  \textbf{(a)}~Model-size scaling across the tiny/small/full variants;
  \textbf{(b)}~training-data scaling across $5$/$12$/$40$-year windows. Both
  capacity and data reduce error at every lead, with diminishing returns at the
  largest scale.}
  \label{fig:scaling}
\end{figure}

We examine parameter scaling using three variants per task under the identical
configuration: (i) \emph{tiny} (embedding width $32$, $1.9$\,M parameters),
(ii) \emph{small} (width $48$, $3.9$\,M), and (iii) the \emph{full} model used
throughout (width $64$, $6.0$\,M); full variant configurations are listed in
Appendix~\ref{app:scaling}. RMSE decreases monotonically on the same
test set for both tasks: surge $0.012\!\to\!0.009\!\to\!0.008$\,m and water
level $0.025\!\to\!0.021\!\to\!0.019$\,m. Figure~\ref{fig:scaling}
shows that the full model dominates across the 11\,h window, with larger gains
at longer leads. However, the RMSE starts to saturate beyond the small model,
indicating that the chosen full size provides a favorable balance between
accuracy and computational cost.

We complement this with a \emph{data}-scaling study, retraining the full model
on $5$, $12$, and the full $40$-year training record (1979--2018) of CORA reanalysis under an identical
configuration. RMSE again decreases monotonically on the same test set as more
history is seen: surge $0.012\!\to\!0.010\!\to\!0.008$\,m (with $R^2$
rising from $0.98$ to $0.99$) and water level
$0.025\!\to\!0.019\!\to\!0.019$\,m ($R^2\approx1.00$ throughout).
Figure~\ref{fig:scaling}(b) shows that additional years help at every lead, but
the marginal gain shrinks with scale: surge keeps improving appreciably out to
$40$ years, water-level prediction, dominated by the regular tidal signal, largely saturates after $12$ years. The multi-decadal record is thus
most valuable for the harder surge-anomaly task, and motivates training on the
full reanalysis.

\subsection{Case Study}
\begin{figure}[t]
  \centering
  \includegraphics[width=\columnwidth]{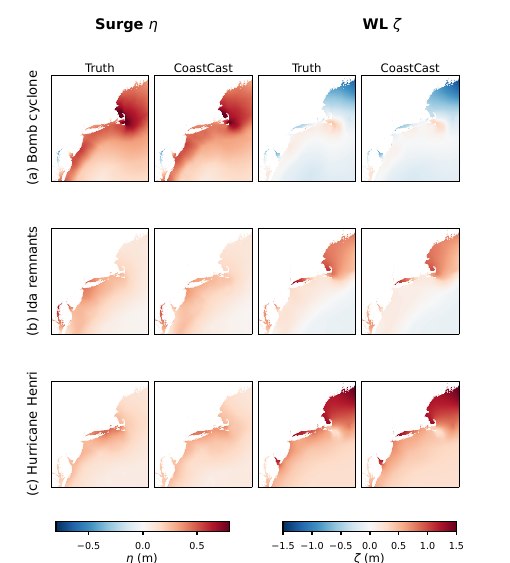}
  \caption{\textbf{Spatial snapshots at event peak.} Rows: three severe events
    \textbf{(a)--(c)}; columns: surge model ($\eta$) and water level model
    ($\zeta$), each as CORA truth vs.\ CoastCast at a $+24$\,h lead. Colorbars are
    shared per model.}
  \label{fig:snapshots}
\end{figure}

\begin{figure*}[t]
  \centering
  \includegraphics[width=\textwidth]{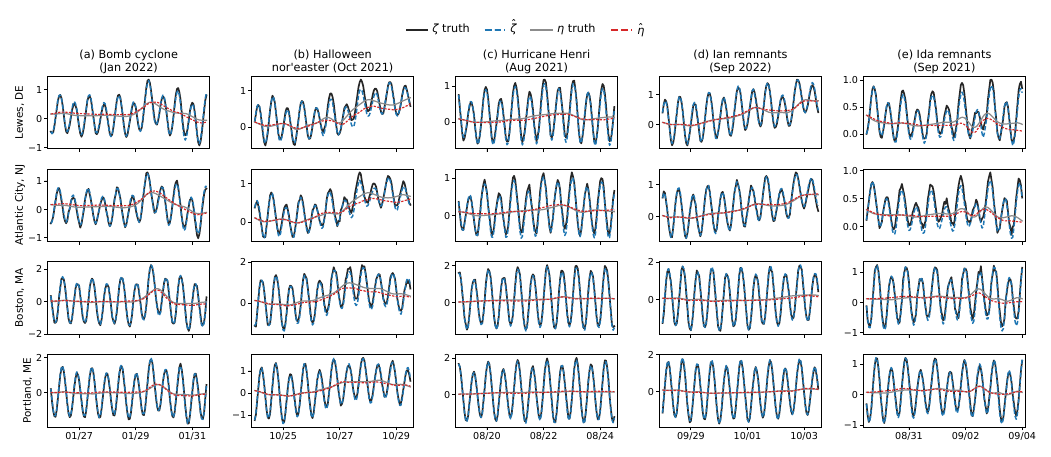}
  \caption{\textbf{Storm-event gauge hindcasts ($132$h autoregressive rollout).}
Four NOAA CO-OPS gauges from south to north are evaluated across five events: \textbf{(a)} January 2022 bomb cyclone, \textbf{(b)} Halloween nor'easter, \textbf{(c)} Hurricane Henri, \textbf{(d)} Ian remnants, and \textbf{(e)} Ida remnants. Each panel shows one continuous rollout comparing CORA truth with CoastCast for water level ($\zeta$; black/blue) and surge anomaly ($\eta$; gray/dashed red).}

  \label{fig:gauges}
\end{figure*}

\begin{figure}[t]
  \centering
  \includegraphics[width=\columnwidth]{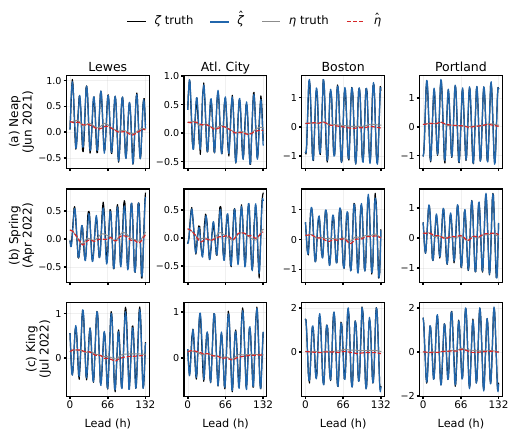}
  \caption{\textbf{Tide-dominant gauge hindcasts ($132$\,h rollout).}
Three calm tide-dominated periods spanning the spring--neap cycle---\textbf{(a)} neap tide (Jun 2021), \textbf{(b)} spring tide (Apr 2022), and \textbf{(c)} king tide during the 13 July 2022 perigean-spring supermoon---shown across four representative gauges. Each panel compares CORA truth with CoastCast for water level ($\zeta$; black/blue) and surge anomaly ($\eta$; gray/dashed red).}

  \label{fig:tides}
\end{figure}

We examine the eight case-study events of Table~\ref{tab:cases} in detail.
Figure~\ref{fig:snapshots} shows, for three severe events, the peak surge ($\eta$)
and water level ($\zeta$) fields (CORA truth vs.\ \textit{CoastCast} at a $+24$\,h lead):
\textit{CoastCast} reproduces the spatial structure across the Mid-Atlantic Bight with errors
of a few hundredths of a meter over most of the domain.
Figures~\ref{fig:gauges} and~\ref{fig:tides} give the full $132$\,h hindcast at four
representative gauges, each as a single autoregressive rollout from one initial condition.
For the five storm events (Fig.~\ref{fig:gauges}), the water level prediction (blue)
tracks the tidal oscillation closely through the entire horizon, while the surge component
(red) captures the storm-driven departures, with errors growing only gradually at the longest
leads. Figure~\ref{fig:tides} isolates three tide-dominant periods spanning the spring--neap
cycle---a neap tide (Jun 2021), a spring tide (Apr 2022), and a king tide (the 13 July 2022
perigean-spring supermoon): here the surge is near zero and $\zeta$ is governed by the large
astronomical tide, which \textit{CoastCast} reproduces with no spurious surge across all gauges and the
full horizon.
The lower surge $R^2$ on calm events
reflects their near-zero surge variance (the denominator of $R^2$) rather than large
errors; absolute gauge RMSE stays at $0.028$--$0.047$\,m, whereas the operationally extreme events retain high $R^2$ alongside the largest peaks.
Crucially for flood warning, \textit{CoastCast} captures storm peaks within $0.044$--$0.081$\,m and $\sim$1.6\,h in timing out to $120$\,h, with independent NOAA gauge validation showing only modest additional error over CORA (Appendix~\ref{app:observational}). 

\begin{table}[t]
\centering\small
\caption{Case-study events (2021--2022). Surge and WL gauge RMSE (m) / $R^2$ over the
$132$\,h hindcast at the nine gauges.}
\label{tab:cases}
\setlength{\tabcolsep}{3.5pt}
\begin{tabular}{llcccc}
\toprule
 & & \multicolumn{2}{c}{\textbf{Surge}} & \multicolumn{2}{c}{\textbf{WL}} \\
\cmidrule(lr){3-4}\cmidrule(lr){5-6}
\textbf{Event} & \textbf{Tier} & RMSE & $R^2$ & RMSE & $R^2$ \\
\midrule
Henri              & severe & 0.039 & 0.80 & 0.067 & 0.99 \\
Ida remnants       & severe & 0.053 & 0.70 & 0.074 & 0.98 \\
Bomb cyclone       & severe & 0.060 & 0.91 & 0.061 & 0.99 \\
Halloween nor'easter & mild   & 0.085 & 0.96 & 0.082 & 0.98 \\
Ian remnants       & mild   & 0.031 & 0.98 & 0.056 & 0.99 \\
Calm (Jun'21)      & calm   & 0.028 & 0.83 & 0.042 & 1.00 \\
Calm (Apr'22)      & calm   & 0.036 & 0.80 & 0.051 & 0.99 \\
Calm (Jul'22)      & calm   & 0.047 & 0.57 & 0.043 & 1.00 \\
\bottomrule
\end{tabular}
\end{table}


\section{Conclusion and Future Work}
In this paper, we present \textit{CoastCast}, an AI surrogate for coastal storm
surge and water level prediction. Our key contributions include (i) a
44-year AI-ready coastal forecasting dataset with decomposed surge, tidal, and
multi-source forcing data; (ii) two surrogates for large-scale
coastal surge and water level forecasting; and (iii) accurate multi-day
predictions with sub-second inference across the U.S. East Coast. By leveraging
large-scale coastal reanalysis data and a spatiotemporal transformer
architecture, \textit{CoastCast} outperforms recurrent and convolutional
baselines in both speed and accuracy. To the best of our knowledge, this is the
first AI surrogate for storm surge and water level forecasting at this
data scale. This offers coastal scientists a practical tool for real-time
forecasting, scenario analysis, and coastal hazard assessment.

For future work, we believe that leveraging the original unstructured mesh data
can further reduce forecasting errors during extreme surge events. Our current
downsampled regular-grid representation may fail to preserve fine-scale coastal
structures, where node density is high and surge dynamics exhibit strong spatial
heterogeneity. To address this limitation, we plan to extend our approach toward
graph-based architectures that operate directly on the native unstructured mesh,
enabling better preservation of the underlying spatial topology and coastal
complexity. In addition, the present study evaluates \textit{CoastCast} in a reanalysis-conditioned hindcast setting, a natural next step is to transition the framework toward true forecast-mode operation by coupling the surrogate with prognostic atmospheric forecasts and forecasted open-boundary conditions from operational ocean guidance systems. This will enable evaluation under realistic forcing and boundary-condition uncertainty and move the framework closer to operational coastal water-level forecasting.

\section*{Acknowledgments}
This material is based upon work supported by NOAA through SECOORA
(Southeast Coastal Ocean Observing Regional Association) under Grant
``Laying the Foundation for AI-Powered Coastal Modeling: Operational
Infrastructure and a Surrogate Storm-Surge Pilot'' No. NA21NOS0120097, and
the National Science Foundation (NSF) under Grant Nos. IIS-2147908,
IIS-2207072, OAC-2152085, OAC-2402946, and OAC-2410884.

\FloatBarrier

\bibliographystyle{ACM-Reference-Format}
\bibliography{ref}
\appendix

\section{Architecture Details}
\label{app:architecture}

Table~\ref{tab:arch_backbone} summarizes the architectural hyperparameters of the
CoastCast backbone. The model follows a three-stage hierarchical
design. The stage-depth vector $[1,2,4]$ means that the first, second, and third
encoder stages contain $1$, $2$, and $4$ spatiotemporal attention blocks,
respectively. The attention-head vector $[2,4,8]$ increases capacity with depth,
keeping early layers lightweight while giving the bottleneck stage greater reach
for long-range dependency modeling. The patch size $5{\times}5{\times}1$ groups
nearby spatial grid cells into tokens while preserving the hourly temporal
resolution at the patch-embedding stage; patch merging between stages enlarges the
effective receptive field. At the bottleneck, the stage-2 window covers the full
temporal extent ($4{\times}4{\times}4$ tokens), enabling direct information flow
from the initial condition to every output forecast lead before the decoder
reconstructs the full-resolution fields.

\begin{table}[H]
\centering
\caption{CoastCast backbone architecture.}
\label{tab:arch_backbone}
\setlength{\tabcolsep}{4pt}
\begin{tabular}{ll}
\toprule
\textbf{Hyperparameter} & \textbf{Value} \\
\midrule
Backbone & Spatiotemporal Swin Transformer \\
Embedding width & 64 \\
Stage depths & [1, 2, 4] (blocks per stage) \\
Attention heads & [2, 4, 8] (heads per stage) \\
Channel multiplier & 2 (doubles per stage) \\
MLP ratio & 2.0 \\
Patch size & $5{\times}5{\times}1$ (H$\times$W$\times$T) \\
Stage-0/1 window & $2{\times}2{\times}4$ \\
Stage-2 window & $4{\times}4{\times}4$ (global in T at bottleneck) \\
Last-layer full-MSA & Enabled \\
Factorized bottleneck & Disabled \\
Total parameters & 6.0\,M \\
\bottomrule
\end{tabular}
\end{table}

\section{Model Configuration Comparison}
\label{app:hyperparams}

Table~\ref{tab:arch_compare} compares the model configurations of CoastCast and
the two baselines side by side. All three are trained under the identical data
split and protocol (AdamW, $\text{lr}=3\!\times\!10^{-4}$, weight decay $10^{-5}$,
plateau schedule, gradient clipping $\|\nabla\|_2\!\le\!1$, bfloat16) so that
architecture is the only variable; they differ only in how they mix space and
time and in per-model batch size ($16/12$ for CoastCast vs.\ $6/4$ for the
baselines, surge/WL).

\begin{table}[H]
\centering
\caption{Model configuration comparison. All three models share the encoder/decoder topology and differ only in how they mix space and time.}
\label{tab:arch_compare}
\setlength{\tabcolsep}{2.5pt}
\renewcommand{\arraystretch}{1.1}
\scriptsize
\begin{tabular}{@{}p{1.45cm}p{2.0cm}p{1.85cm}p{1.85cm}@{}}
\toprule
\textbf{Property} & \textbf{CoastCast} & \textbf{3D U-Net} & \textbf{ConvLSTM-UNet} \\
\midrule
Family & Swin Transformer & 3D Conv U-Net & ConvLSTM U-Net \\
ST mixing & Shifted-window attn. & $3{\times}3{\times}3$ conv. & ConvLSTM ($3{\times}3$) \\
Temporal & Joint in attn. & $3{\times}3{\times}3$ conv ($T$ kept) & Recurrent over $T$ \\
Enc. channels & $64{\to}128{\to}256$ & $32{\to}64{\to}128{\to}256$ & $32{\to}64{\to}128{\to}256$ \\
Stages & 3 & 3 $+$ bottleneck & 3 \\
Bottleneck & Full $(H{\times}W{\times}T)$ MSA & $256$-ch 3D conv & $256$-ch ConvLSTM \\
Down-sample & Patch merge ($\times2$) & MaxPool3d $(1,2,2)$ & MaxPool2d $(2,2)$ \\
Decoder & U-Net skips & 3D U-Net skips & 2D per-frame skips \\
Astro scalars (WL) & 7, Linear$\to$bcast & not used$^{\dagger}$ & not used$^{\dagger}$ \\
Parameters & $6.0$\,M & $5.4$\,M & $5.4$\,M \\
\bottomrule
\end{tabular}
\\[2pt]
{\scriptsize $^{\dagger}$ The 2 spatial astro channels (moon/sun altitude) enter all
WL models via $C_{\text{in}}{=}7$; only the 7 global astro scalars require
CoastCast's scalar-conditioning pathway.}
\end{table}

\section{Scaling-Study Configurations}
\label{app:scaling}

To evaluate the effect of model capacity (Section~\ref{sec:scaling}), we train three
CoastCast variants that share the same three-stage spatiotemporal swin transformer topology, window
sizes, patch size ($5{\times}5{\times}1$), channel multiplier ($2$), and MLP ratio
($2.0$), and differ only in embedding width, stage depths, and attention heads.
Table~\ref{tab:arch_scaling} lists the three configurations; the \emph{Full} variant
is the model used in all other experiments.

\begin{table}[H]
\centering
\caption{CoastCast model-scaling variants used in the scaling test
(Section~\ref{sec:scaling}).}
\label{tab:arch_scaling}
\setlength{\tabcolsep}{4pt}
\begin{tabular}{lcccc}
\toprule
\textbf{Variant} & \textbf{Embed.} & \textbf{Depths} & \textbf{Heads} & \textbf{Params} \\
\midrule
Tiny  & 32 & $[1,2,2]$ & $[1,2,4]$ & $1.9$\,M \\
Small & 48 & $[1,2,4]$ & $[2,4,8]$ & $3.9$\,M \\
Full (ours) & 64 & $[1,2,4]$ & $[2,4,8]$ & $6.0$\,M \\
\bottomrule
\end{tabular}
\end{table}

\section{Additional Evaluation Results}
\label{app:extra}

\noindent\textbf{Per-gauge surge accuracy.}
Table~\ref{tab:per_gauge} breaks down the single-window surge accuracy at each of
the nine NOAA CO-OPS tide stations (stride-8 test set, 2021--2022), confirming that
skill is spatially consistent across the domain: per-gauge RMSE stays within
$0.017$--$0.028$\,m and $R^2 \geq 0.97$ at every station.

\begin{table}[H]
\centering
\caption{Per-gauge single-window surge accuracy at the nine NOAA CO-OPS stations
(stride-8 test set, 2021--2022).}
\label{tab:per_gauge}
\setlength{\tabcolsep}{4pt}
\footnotesize
\begin{tabular}{lccc}
\toprule
\textbf{Station} & \textbf{RMSE\,(m)} & \textbf{MAE\,(m)} & \textbf{$R^2$} \\
\midrule
Newport, RI        & 0.017 & 0.012 & 0.98 \\
Sandy Hook, NJ     & 0.019 & 0.013 & 0.99 \\
Portland, ME       & 0.019 & 0.013 & 0.98 \\
Atlantic City, NJ  & 0.020 & 0.013 & 0.99 \\
Lewes, DE          & 0.020 & 0.014 & 0.99 \\
Cambridge, MD      & 0.021 & 0.015 & 0.98 \\
Boston, MA         & 0.021 & 0.015 & 0.97 \\
The Battery, NY    & 0.023 & 0.015 & 0.98 \\
Bridgeport, CT     & 0.028 & 0.019 & 0.97 \\
\bottomrule
\end{tabular}
\end{table}

\noindent\textbf{Storm-peak skill (water level).}
For coastal flood warning, accurately predicting the magnitude and timing of the \emph{peak} water level is often more critical than minimizing period-averaged error. Table~\ref{tab:peak}
reports the peak amplitude and timing errors at the nine gauges, averaged over the five
storm case-study events, as a function of forecast lead. Even at a $120$\,h lead, CoastCast
holds the peak height to within $0.102$\,m and the mean peak-timing error to $0.42$\,h;
the small negative amplitude bias indicates a slight, systematic under-prediction of the
highest water levels.

\begin{table}[H]
\centering
\caption{Water-level storm-peak errors vs.\ forecast lead, averaged over the nine gauges
and the five storm case-study events. Amplitude bias is signed (negative = under-prediction);
$|{\cdot}|$ is the mean absolute error, and timing is hourly-resolved.}
\label{tab:peak}
\setlength{\tabcolsep}{4pt}
\small
\begin{tabular}{cccc}
\toprule
\textbf{Lead} & \textbf{Amp.\ bias\,(m)} & \textbf{$|$Amp.\ err$|$\,(m)} & \textbf{$|$Time err$|$\,(h)} \\
\midrule
$1$\,h   & $-0.038$ & 0.050 & 0.60 \\
$3$\,h   & $-0.041$ & 0.063 & 0.47 \\
$12$\,h  & $-0.048$ & 0.078 & 0.56 \\
$24$\,h  & $-0.038$ & 0.099 & 0.93 \\
$48$\,h  & $-0.069$ & 0.098 & 0.76 \\
$72$\,h  & $-0.079$ & 0.105 & 1.02 \\
$120$\,h & $-0.070$ & 0.102 & 0.42 \\
\bottomrule
\end{tabular}
\end{table}

\section{Validation Against Tide-Gauge Observations}
\label{app:observational}

To assess whether \textit{CoastCast} introduces error beyond its CORA reference, we compare
both against independent NOAA CO-OPS observations over the eight case-study events. Observations are retrieved from NOAA CO-OPS tide-gauge stations and
referenced to mean sea level (MSL)~\cite{noaa_coops_api}, the same datum
as CORA. The comparison is restricted
to water level, as surge anomaly is not directly observed.

Table~\ref{tab:obs_validation} summarizes the pooled performance across the nine gauges within each $132$\,h window.
\textit{CoastCast} attains $0.111$--$0.147$\,m against observations where CORA attains
$0.105$--$0.138$\,m, so the surrogate stays close to the observational fidelity of its own
reference. The \textit{CoastCast}--CORA error ($0.043$--$0.095$\,m) is smaller than either
model-to-observation error. Moreover, combining the surrogate and CORA errors in quadrature reproduces the observed \textit{CoastCast} error to within $7\%$ across all events, suggesting that the two error contributions are approximately independent and that the dominant discrepancy with observations is inherited from CORA rather than introduced by the surrogate

\begin{table}[H]
\centering
\caption{Water level against NOAA CO-OPS observations (MSL datum), pooled over the nine
gauges within each $132$\,h window.}
\label{tab:obs_validation}
\setlength{\tabcolsep}{3pt}
\footnotesize
\begin{tabular}{@{}lccccc@{}}
\toprule
& \multicolumn{2}{c}{\textbf{\textit{CoastCast} vs.\ obs}} & \multicolumn{2}{c}{\textbf{CORA vs.\ obs}} & \textbf{\textit{CoastCast} vs.\ CORA} \\
\cmidrule(lr){2-3}\cmidrule(lr){4-5}\cmidrule(lr){6-6}
\textbf{Event} & RMSE\,(m) & $R^2$ & RMSE\,(m) & $R^2$ & RMSE\,(m) \\
\midrule
Bomb cyclone & 0.125 & 0.966 & 0.105 & 0.976 & 0.068 \\
Halloween nor'e. & 0.137 & 0.939 & 0.111 & 0.960 & 0.095 \\
Hurricane Henri & 0.144 & 0.962 & 0.118 & 0.975 & 0.078 \\
Ian remnants & 0.147 & 0.953 & 0.138 & 0.958 & 0.055 \\
Ida remnants & 0.134 & 0.917 & 0.116 & 0.938 & 0.086 \\
Calm Jun '21 & 0.111 & 0.964 & 0.107 & 0.966 & 0.043 \\
Calm Apr '22 & 0.111 & 0.954 & 0.105 & 0.959 & 0.054 \\
Calm Jul '22 & 0.119 & 0.976 & 0.113 & 0.978 & 0.044 \\
\bottomrule
\end{tabular}
\end{table}

\end{document}